\documentclass[10pt,letterpaper]{article}

\usepackage[utf8]{inputenc}
\usepackage[T1]{fontenc}
\usepackage{times}
\usepackage[margin=1in]{geometry}
\usepackage{amsmath,amssymb}
\usepackage{graphicx}
\usepackage{tikz}
\usepackage{placeins}
\usepackage{anyfontsize}
\usepackage{xurl}
\definecolor{cmgrey}{HTML}{9CA3AF}\definecolor{cmgreen}{HTML}{2C7253}\definecolor{cmink}{HTML}{253244}
\newsavebox\cmbox
\usepackage{booktabs}
\usepackage{enumitem}
\usepackage[table]{xcolor}
\usepackage[font=small,labelfont=bf]{caption}
\usepackage{subcaption}
\usepackage[numbers,sort&compress]{natbib}
\usepackage[most]{tcolorbox}
\usepackage[colorlinks=true,allcolors=blue!60!black]{hyperref}
\usepackage{titlesec}
\usepackage{float}

\usepackage{array}
\titleformat{\section}{\large\bfseries}{\thesection}{0.75em}{}
\titleformat{\subsection}{\normalsize\bfseries}{\thesubsection}{0.75em}{}
\titleformat{\subsubsection}{\normalsize\bfseries}{\thesubsubsection}{0.75em}{}
\titlespacing*{\section}{0pt}{10pt}{4pt}
\titlespacing*{\subsection}{0pt}{8pt}{3pt}
\titlespacing*{\subsubsection}{0pt}{6pt}{2pt}
\setlist{nosep,leftmargin=1.4em}
\graphicspath{{figures/}}

\newif\ifshownotes
\shownotestrue
\newif\ifshowboxes
\showboxesfalse

\newtcolorbox{notes}[1][Notes from sync]{enhanced,breakable,
  colback=blue!4,colframe=blue!45!black,boxrule=0.5pt,arc=1.5pt,
  left=5pt,right=5pt,top=3pt,bottom=3pt,
  fonttitle=\bfseries\small,title={#1},fontupper=\small}
\newtcolorbox{checkbox}[1][Claim check]{enhanced,breakable,
  colback=orange!6,colframe=orange!70!black,boxrule=0.5pt,arc=1.5pt,
  left=5pt,right=5pt,top=3pt,bottom=3pt,
  fonttitle=\bfseries\small,title={#1},fontupper=\small}
\newcommand{\factcheck}[2][Claim check (21 Nov 2026)]{\ifshowboxes\begin{checkbox}[#1]#2\end{checkbox}\fi}
\newcommand{\ok}{\textcolor{green!45!black}{\textbf{CORRECT}}}
\newcommand{\partly}{\textcolor{orange!80!black}{\textbf{PARTLY}}}
\newcommand{\wrong}{\textcolor{red!75!black}{\textbf{INCORRECT}}}
\newcommand{\opinion}{\textcolor{black!60}{\textbf{OPINION}}}

\newcommand{\outline}[2][Notes from sync]{\ifshowboxes\begin{notes}[#1]#2\end{notes}\fi}

\newcommand{\figplaceholder}[2]{%
  \fcolorbox{red!75!black}{red!4}{\parbox[c][#1][c]{0.97\linewidth}{\centering\small\textcolor{red!75!black}{#2}}}}

\newcommand{\method}{TickTac}

\title{\vspace{-1.5em}\LARGE\bfseries TickTac: Long-Context Tactile Diffusion Policy}

\author{%
  \textbf{Rahul Krishna}$^{1}$ \quad
  \textbf{Cosima du Pasquier}$^{1}$\\[4pt]
  $^{1}$Haptica Robotics, San Francisco, CA\\[2pt]
  \small Correspondence: rahul@hapticarobotics.com}
\date{}

\begin{document}
\maketitle
\vspace{-2.5em}

\begin{quote}
\textbf{Abstract:}
Touch lets humans regulate grip force, recognize what they hold and sense slip, yet most imitation learning policies for manipulation rely on vision and proprioception alone, and adding tactile signals to them does not help uniformly. We ask which capabilities pressure-based touch adds to an imitation learning policy, and through which mechanism. We present \method, a framework that adds low-dimensional pneumatic pressure sensing to a standard Diffusion Policy one feature at a time, and test each feature on a task that depends on it. First, closed-loop control of grip pressure raised the success rate of blackberry picking from 30\% to 80\%, with lower and more consistent grasp pressure. Second, a long-context pressure encoder let the policy sort objects without vision with 83.3\% accuracy, against 36.7\% without pressure. In sorting, pressure concatenated directly to the observations fell short of our encoder, which suggests that how pressure enters a policy matters as much as its presence.
\end{quote}

\begin{quote}
\textbf{Keywords:} Tactile Sensing, Imitation Learning, Diffusion Policy, Long Context
\end{quote}

\outline[Notes from sync: framing and logistics]{
\begin{itemize}
  \item Highest level message, as we phrased it: ``In this paper we show that pressure based tactile increases success rate in Diffusion Policy by X. To achieve this we developed a new framework. We benchmark it against one task and show its effectiveness on 3 novel tasks.''
  \item It is an exploration paper. The framing question is \textbf{Where is tactile useful?}
  \item Hardware is \emph{not} the contribution.
  \item Name candidates: ``Long Context Tactile Diffusion Policy'' or similar.
  \item Length: target about 8 pages, up to 10 is fine for arXiv as long as everything in there is useful. Vanilla structure for now (intro, methods, results, discussion with a future work paragraph); venue is undecided and the format can be adapted later.
  \item Rule for the whole paper: always keep the same order everywhere (contributions, methods, results, discussion): (1) where is tactile useful, (2) long context framework, (3) validation on novel tasks.
  \item Write too much rather than too little. Extra material can move to the appendix or a supplementary file.
  \item Timeline: results final Sun 22 Nov (Rahul). Scratch notes for methods and discussion by Mon 23 Nov, writing Mon and Tue (Rahul). Introduction draft early in the week of 23 Nov (Cosima). Figures back and forth late that week. Paper done Sun 29 Nov. Project website and GitHub page during the break (Rahul).
\end{itemize}}

\begin{center}
  \includegraphics[width=\textwidth]{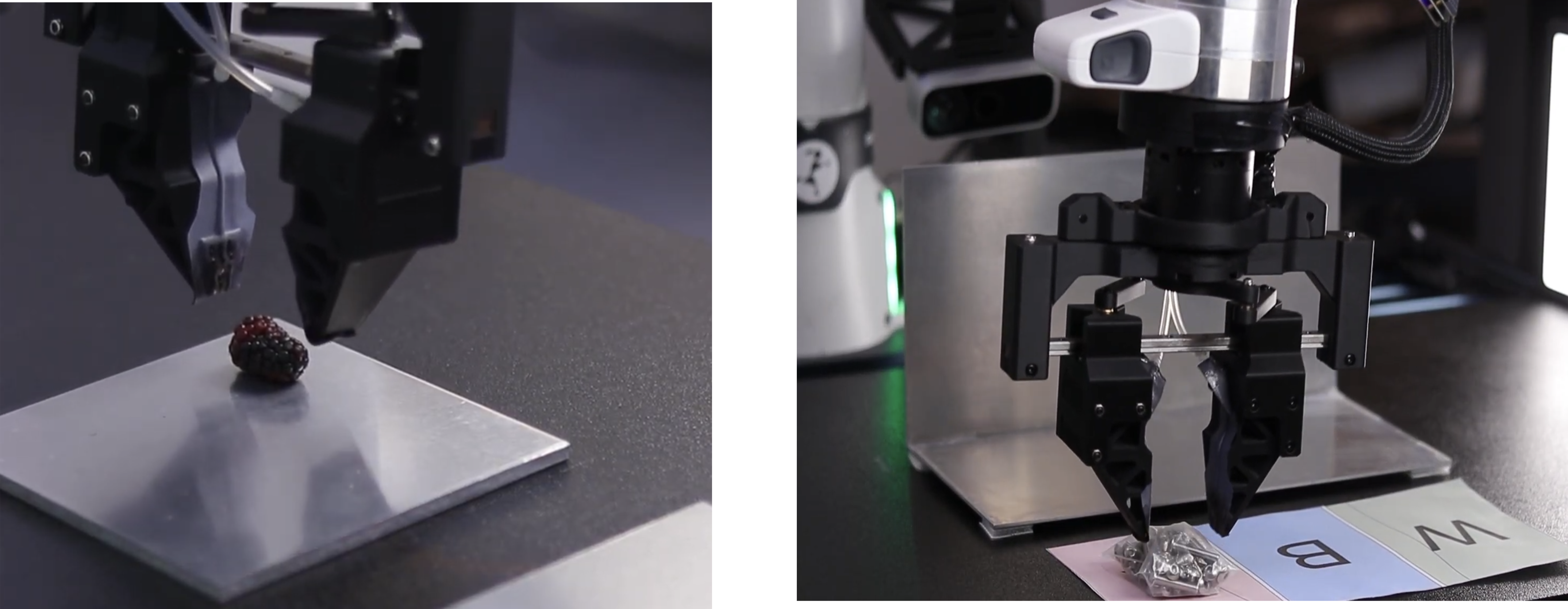}
  \captionof{figure}{\textbf{\method\ adds pressure-based
  touch to a standard diffusion policy one capability at
  a time.} From left to right: blackberry picking tests closed-loop pressure control and sorting tests the long-context pressure encoder.}
  \label{fig:teaser}
\end{center}

\section{Introduction}
\label{sec:intro}

Human dexterity depends heavily on touch: we regulate grip force, recognize what we are holding, and notice when an object begins to slip largely through the skin, often without looking at our hands~\cite{johansson2009coding,lederman1987hand}. Robot learning has not developed comparable habits. Prof. Em. Rodney Brooks has argued that collecting visual data alone is not collecting the right data for dexterity, and that, unlike speech and vision, there is no established tradition of capturing, storing and replaying touch~\cite{brooks2025dexterity}. Touch has accordingly remained secondary in sensorimotor learning~\cite{bhirangi2024anyskin}, and the majority of imitation learning work for manipulation still relies on cameras and proprioception alone~\cite{funk2025match}.

To address this gap, recent work has focused on integrating tactile signals into imitation learning policies. Current methods track a force predicted by the policy with a low-level controller~\cite{farm2025,adeniji2025feel}, add a fast tactile feedback loop beneath a slower diffusion policy~\cite{xue2025reactive}, or pretrain general representations of tactile images~\cite{higuera2024sparsh}. Yet adding touch does not help uniformly. In controlled comparisons, tactile images combined with visual features underperformed compared to vision-only policies on several tasks~\cite{saka2026contact,luu2025manifeel}, and a diffusion policy with an added tactile embedding performed worse than its vision-only counterpart on two of three contact-rich tasks~\cite{xue2025reactive}. How touch is encoded, and for which purpose, therefore matters as much as whether it is present at all. We review these approaches in more detail in Section~\ref{sec:related}.

Among these approaches, two stand out for turning touch from an observation into a control target. FARM~\cite{farm2025} places grip force in the action space of a diffusion policy and tracks it with a PID controller, succeeding on grape picking and screw tightening where a vision-only policy failed entirely, while Feel the Force~\cite{adeniji2025feel} learns the forces humans apply from glove demonstrations and has the robot track them. Together, they show that touch is effective as a target for a low-level controller, but neither is designed to use what the gripper felt earlier in an episode: FARM is a short-context policy that conditions on its two most recent observations, and Feel the Force describes no memory mechanism~\cite{adeniji2025feel}. History-dependent tasks, in which the right action depends on earlier contact, therefore fall outside what these policies can represent.

This limitation comes down to time. Remembering earlier contact requires a history of observations, and fine contact events such as slip appear as temporal and spectral signatures in a tactile signal rather than in any single reading~\cite{vanwyk2018slip,shang2025forte}. Policies that condition on such an extended history, which we call long-context, remain the exception in imitation learning, because long image histories are expensive to process and hard to learn from~\cite{torne2025ptp}: naive history conditioning can perform worse than none at all~\cite{sobolmark2026bpp}, and current remedies rely on auxiliary losses, vision-language models or large vision-language-action models~\cite{torne2025ptp,sobolmark2026bpp,shah2026halo,torne2026mem}, none of which use touch. Tactile signals offer a cheaper source of memory, because they are low dimensional and change precisely at the moments of contact. Wang et al.~\cite{wang2026tacmamba} demonstrated this with force histories inside a large vision-language-action model, but whether a low-dimensional pressure history can provide comparable memory within a standard diffusion policy has not yet been examined.

Examining this requires separating what touch contributes to a policy: regulating force, as FARM and Feel the Force do, or remembering earlier contact. Recent studies that ask where touch helps have compared tactile and vision-only policies across tasks~\cite{luu2025manifeel,saka2026contact,zorin2026taco} or removed touch from a trained policy at deployment~\cite{deshmukh2026baoding}, and consistently find that it helps unevenly, with the largest gains in contact-dominated tasks and when vision is degraded. They sort tasks by type or by sensor, however, rather than by these contributions, and none of them uses a pneumatic pressure signal. In this work, we therefore ask which of these capabilities pressure-based touch adds to an imitation learning policy, and through which mechanism. To keep the answer reproducible, we build on the original Diffusion Policy~\cite{chi2023diffusion} and change as little of its architecture as possible. This choice also reflects our goal of minimizing the threshold for using pressure data in a standard policy.

We address these gaps with a framework that adds pressure sensing to a standard diffusion policy one feature at a time, where each feature targets one capability of touch and is tested on a task that depends on it. First, building on FARM~\cite{farm2025}, we close the loop on grip pressure, with the policy predicting a target pressure that a low-level controller tracks; where FARM estimates force from tactile images, we track a low-dimensional pressure signal that is measured directly, which removes the need for an image encoder and a force model and keeps long histories cheap to process. We test it on picking blackberries without crushing them. Second, we introduce a long-context pressure encoder that gives the policy memory from the temporal and frequency-domain features of a low-dimensional pressure history, and test it on sorting objects without vision by the stiffness patterns they produce when squeezed. We evaluate both on a Franka FR3 robot with pneumatic tactile sensors on a parallel gripper, comparing policies with and without pressure observations over 20 to 30 trials per condition, and report where touch does not help as well as where it does.

\section{Related Work}
\label{sec:related}

\paragraph{When does touch help?}
A growing body of work investigates the contribution of
tactile feedback to learned manipulation policies.
Funk et al.~\cite{funk2025match} showed that
incorporating an event-based tactile sensor increased
match-lighting success from 20\% to 80\%.
Luu et al.~\cite{luu2025manifeel} introduced ManiFeel,
a benchmark for visuotactile policy learning, and found
that tactile force fields were particularly beneficial
for contact-rich insertion tasks, while tactile images
improved performance under occlusion and poor lighting
but reduced success on gear assembly.
Similarly, Saka et al.~\cite{saka2026contact} found
marginal benefits from touch in geometry-dominant
disassembly tasks, consistent improvements from
structured force-field representations, and performance
degradation from raw tactile images in three of five
real-world tasks.
Zorin et al.~\cite{zorin2026taco} compared six tactile
sensors within a unified imitation learning framework,
demonstrating that the utility of touch depends on
sensor modality, material properties, and task.
Deshmukh et al.~\cite{deshmukh2026baoding} further
showed that binary tactile feedback enables a
reinforcement learning policy for Baoding ball rotation
to correct deviations from a learned gait rather than
being necessary to generate the gait itself.
Together, these studies demonstrate that the benefits
of touch are task- and representation-dependent.
Our work complements these findings by investigating
the distinct roles of force regulation, temporal
context, and spectral information in learned
manipulation policies using a single pressure-based
sensing modality.

\paragraph{Touch for force regulation.}
Several methods incorporate tactile feedback directly into
the action space of learned policies to regulate grip force.
Helmut et al.~\cite{farm2025} argue that most imitation
learning methods treat tactile feedback as a passive
observation. Their FARM diffusion policy instead predicts
end-effector pose, grip width, and desired grip force,
conditioned on spatial force distributions estimated from
GelSight Mini images. A PID controller tracks the predicted
force at 25~Hz during contact, achieving success rates of
95\% and 100\% on grape picking and screw tightening,
respectively, compared to 0\% for a vision-only baseline.
Adeniji et al.~\cite{adeniji2025feel} motivate their
Feel the Force framework by the scalability of human
demonstrations and the difficulty of inferring contact
forces from vision alone. They collect demonstrations
using a tactile glove, train a transformer to predict
motion trajectories and desired contact forces, and
track the predicted forces through closed-loop gripper
control, achieving a 77\% success rate across five
force-sensitive manipulation tasks. Xie et al.~\cite{xie2024force} estimated grip force from motor current and added it as both an input and an output of a diffusion policy, raising success on delicate grasps from 54\% to 82\%. Swann et al.~\cite{swann2025dexfruit} used optical tactile sensors to pick strawberries, tomatoes and blackberries with less bruising, reaching 80\% success on blackberries compared with 58\% for a vision-only policy. Xue et al.~\cite{xue2025reactive} paired a slow latent diffusion policy with a fast tactile loop running at 20 to 30~Hz, so that the robot can react to contact within an action chunk. Outside of policy learning, Shang et al.~\cite{shang2025forte} sensed force and slip through air channels inside compliant fingers and lifted raspberries and potato chips with a reactive controller. These methods show that force regulation from touch is effective, yet the diffusion-based ones among them are short-context policies, conditioning on at most two observation steps.

\paragraph{Memory in visuomotor policies.}
Long-context policies have mostly been studied with vision. Torne et al.~\cite{torne2025ptp} showed that diffusion policies underuse their history and proposed predicting past actions as an auxiliary task. Sobol Mark et al.~\cite{sobolmark2026bpp} argued that naive history conditioning fails because demonstrations cannot cover the space of possible histories, and instead conditioned policies on keyframes selected by a vision-language model, which takes 3 to 5~s per query. Shah et al.~\cite{shah2026halo} distilled vision-language priors into a memory-retrieval policy through an auxiliary question-answering loss, and Torne et al.~\cite{torne2026mem} combined short-term video memory with long-term language memory in a vision-language-action model. Guan et al.~\cite{guan2026dssp} encoded the full history with a state-space model, whereas Agarwal et al.~\cite{agarwal2026long} found naive context scaling less brittle than previously reported, with inference overhead as the main remaining cost. None of these works uses touch. Tactile memory has instead been pursued with explicit models: Abubucker et al.~\cite{abubucker2024tactilememory} identified the shape and pose of known objects from about ten binary touches using a hypothesis ensemble and hand-designed exploration rules, and Lee et al.~\cite{lee2026beacon} conditioned a diffusion policy on a particle-filter belief that, as the authors note, must be hand-crafted for each domain. Learned tactile memory has appeared only recently and within large models: Wang et al.~\cite{wang2026tacmamba} compressed long force histories for a vision-language-action model, Jin et al.~\cite{jin2026tacwam} encoded 32 steps of tactile history within a world action model, and Zhang et al.~\cite{zhang2026ttp} pretrained on strided tactile histories collected with human-worn gloves. Our encoder brings learned tactile memory to a standard diffusion policy, using only a low-dimensional pressure signal.

\paragraph{Spectral signatures of touch.}
Detecting slip from tactile signals has a long history. Yuan et al.~\cite{yuan2015shear} tracked markers on a GelSight sensor to estimate normal, shear and torsional loads and flagged incipient slip from the entropy of the marker displacement field. Fernandez et al.~\cite{fernandez2014slip} detected slip from micro-vibrations in the frequency spectrum of force signals, and Van Wyk and Falco~\cite{vanwyk2018slip} combined spectral analysis with recurrent networks to show that commercial sensors are capable of reliable slip detection, while noting that it was not yet an out-of-the-box capability. More recent work fuses a piezoresistive array with an 8~kHz accelerometer~\cite{jian2026slipsense}, pretrains general representations for optical tactile sensors~\cite{higuera2024sparsh}, or detects slip from the spectrum of pneumatic pressure signals~\cite{shang2025forte}. In these works, slip detection is evaluated as classification or through reactive controllers rather than within learned manipulation policies, and pressure-only sensors must infer shear indirectly~\cite{jian2026slipsense}. We encode the frequency content of the pressure history directly in the policy's observation, so that such signatures can inform the actions it predicts.

\section{Methods}
\label{sec:methods}

\subsection{Hardware and Data Collection}
\label{sec:hardware}
\begin{figure}[t]
  \centering
  \includegraphics[width=\linewidth]{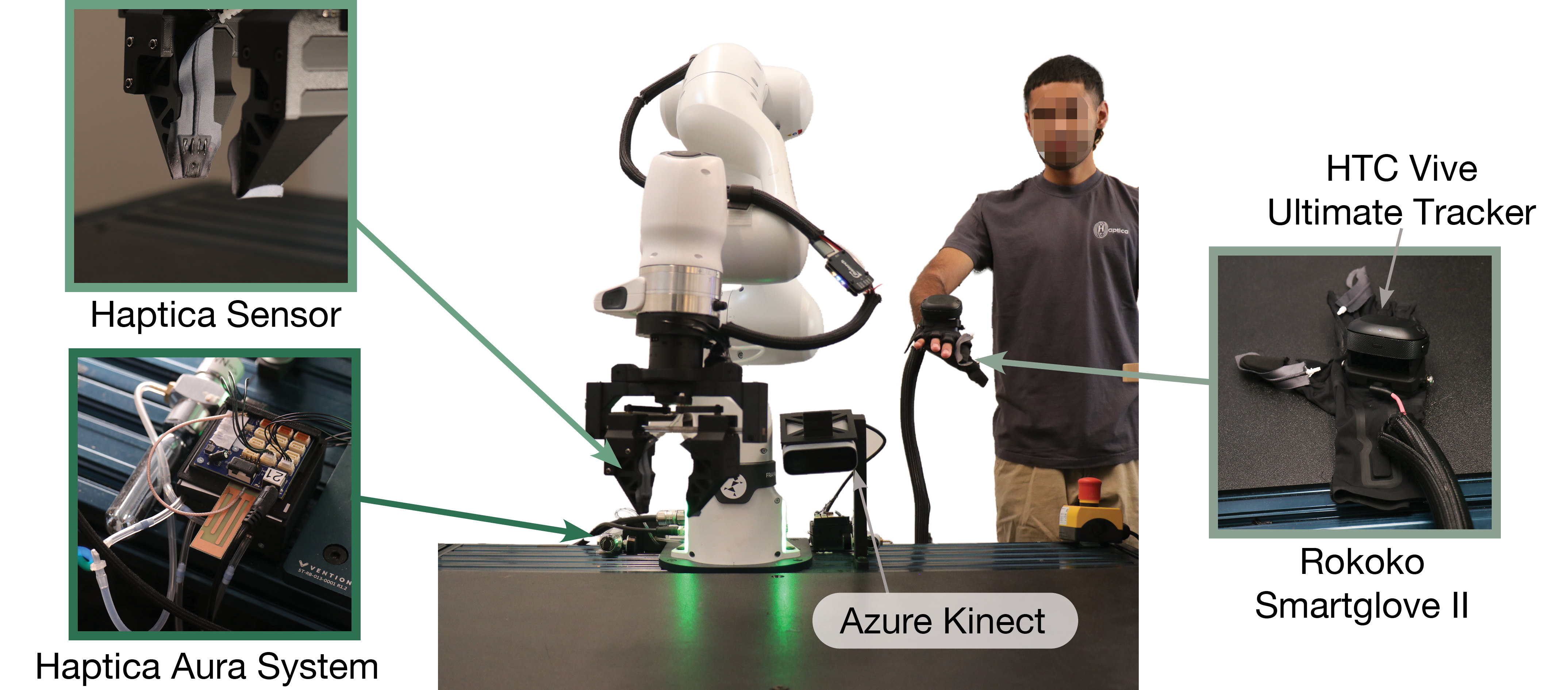}
  \caption{\textbf{Hardware and teleoperation setup.} A Franka FR3 with pneumatic tactile sensors on its parallel gripper (top left), read out by the Haptica Aura system (bottom left). An overhead Azure Kinect provides RGB-D observations. An HTC Vive Ultimate Tracker mounted on a Rokoko Smartglove II is used for teleoperation (right).}
  \label{fig:setup}
\end{figure}

We evaluate \method{} on a Franka FR3 equipped with an open-source parallel gripper driven by a Damiao J4310 motor (Fig.~\ref{fig:setup}). An overhead Azure Kinect provides RGB-D observations. Each gripper finger is instrumented with a pneumatic tactile sensor from the Haptica Aura system, a successor to the wearable device introduced in~\cite{dupasquier2026wearable}. Contact compresses a sealed textile pouch, increasing its internal pressure. The two pressure channels are sampled at 30~Hz and reported in mbar. Although the system supports haptic feedback to the operator, we do not use this functionality during data collection.

We collect demonstrations by teleoperating the end-effector with an HTC Vive Ultimate Tracker. Its 6D pose is obtained using PyVUT and mapped into the robot frame through a fixed change of basis and scaling factor (Appendix~\ref{sec:teleop}). 

\subsection{Diffusion Policy}
\label{sec:policy}
\begin{figure}[tp]
  \centering
  \resizebox{\linewidth}{!}{\input{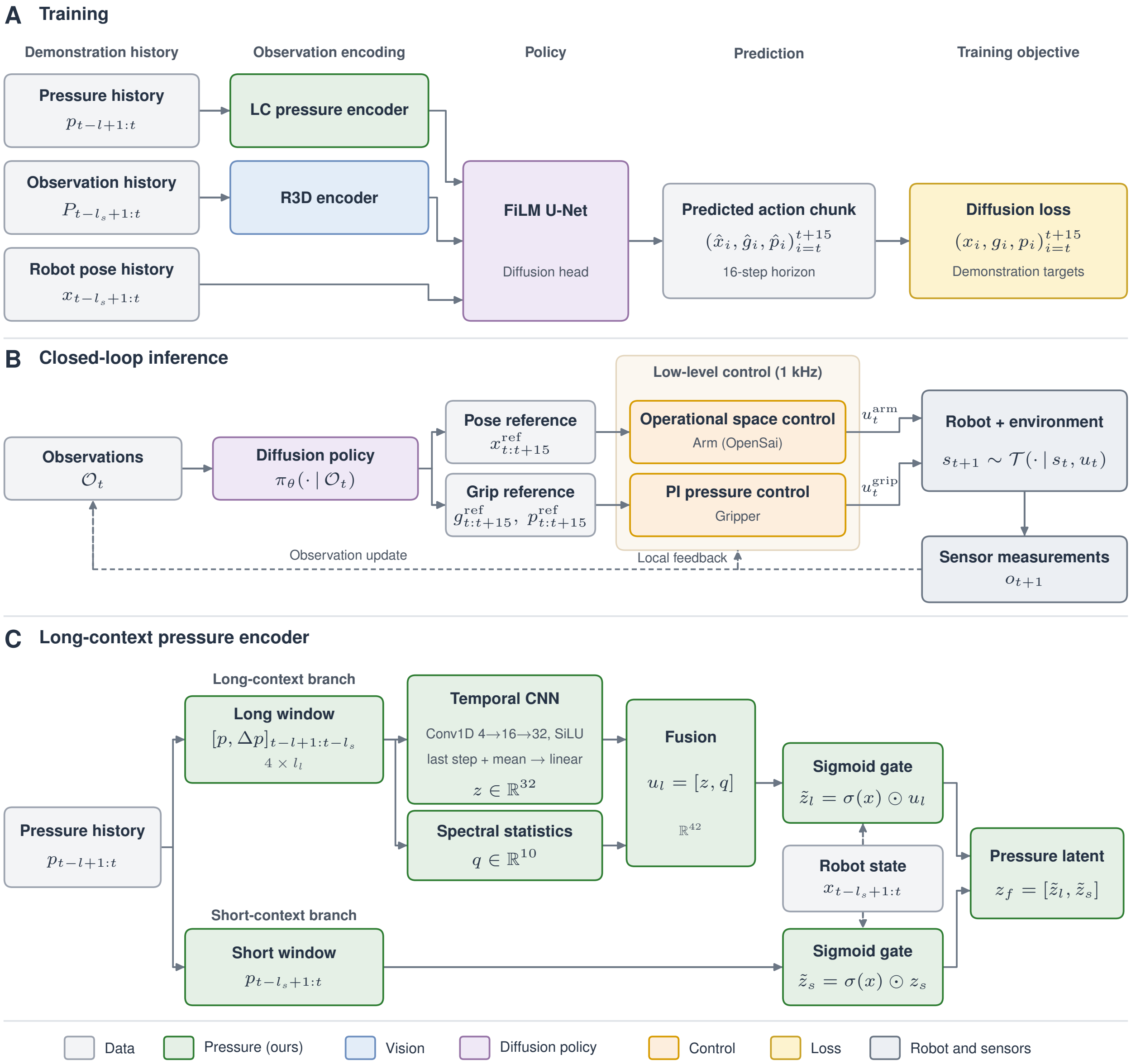}}
  \caption{\textbf{Architecture of \method.} \textbf{A} The long-context pressure encoder and R3D encoder provide conditioning features to a FiLM U-Net that predicts a 16-step action chunk.  \textbf{B} At inference, the predicted references are tracked by operational space control and PI pressure control. \textbf{C} A temporal CNN and spectral statistics encode the long pressure window. The long- and short-context features are independently gated by the robot state and concatenated to form the pressure latent $z_f$.}
  \label{fig:architecture}
\end{figure}

We formulate manipulation as a partially observable Markov decision process and learn a conditional policy $\pi_\theta(\mathcal{A}_t\mid\mathcal{O}_t)$ from demonstrations. Following Diffusion Policy~\cite{chi2023diffusion}, we model a conditional distribution over action chunks using a one-dimensional convolutional U-Net with FiLM conditioning. We retain the diffusion backbone and modify the observation encoder to incorporate tactile history (Fig.~\ref{fig:architecture}).

\paragraph{Pressure preprocessing.}
For each episode $e$, we estimate the no-contact pressure baseline $b^{(e)}\in\mathbb{R}^2$ from the first second of measurements. Given raw pressure $p_i^{\mathrm{raw},(e)}\in\mathbb{R}^2$, we compute
\begin{equation}
  b^{(e)} = \frac{1}{30}\sum_{i=0}^{29}p_i^{\mathrm{raw},(e)},
  \qquad
  p_i^{\mathrm{bc},(e)} = p_i^{\mathrm{raw},(e)}-b^{(e)}.
  \label{eq:pressure_baseline}
\end{equation}
The baseline-corrected measurements are normalized using a common dataset-level transform $\operatorname{Norm}$, yielding $p_i=\operatorname{Norm}(p_i^{\mathrm{bc}})$ for the observation encoder. During training, we perturb the normalized pressure observations with additive Gaussian noise of standard deviation $0.02$.

\paragraph{Observations and actions.}
Let $l_s$ and $l_l$ denote the short- and long-context lengths, respectively, with $l=l_s+l_l$. At time $t$, the policy conditions on the observation history
\begin{equation}
  \mathcal{O}_t = \big\{
    P_{t-l_s+1:t},\,
    p_{t-l+1:t},\,
    x_{t-l_s+1:t}
  \big\},
  \label{eq:observations}
\end{equation}
where $P_i$ is a colored point cloud, $p_i\in\mathbb{R}^2$ is the normalized pressure measurement, and $x_i\in\mathbb{R}^7$ is the end-effector pose, represented by position and a unit quaternion. Each point cloud is processed by a modified R3D encoder with a final attention-pooling layer, yielding a 256-dimensional visual feature per observation. The visual features, robot pose history, and pressure latent $z_f$ (Sec.~\ref{sec:encoder}) form the conditioning vector $c_t$.

The policy predicts a 16-step action chunk,
\begin{equation}
  \widehat{\mathcal{A}}_t =
  (\hat{x}_i,\hat{g}_i,\hat{p}_i)_{i=t}^{t+15},
  \label{eq:actions}
\end{equation}
where $\hat{x}_i$, $\hat{g}_i$, and $\hat{p}_i$ denote the predicted end-effector pose, gripper position, and pressure target, respectively. The pressure target is used by the closed-loop gripper controller (Sec.~\ref{sec:control}).

\subsection{Long-Context Pressure Encoder}
\label{sec:encoder}
The pressure encoder separates recent contact information from longer-term tactile history. We partition $p_{t-l+1:t}$ into two non-overlapping windows,
\begin{equation}
  p_l = p_{t-l+1:t-l_s},
  \qquad
  p_s = p_{t-l_s+1:t}.
  \label{eq:pressure_windows}
\end{equation}
The full history contains $l=8$ and $l=16$ samples for blackberry picking and sorting, respectively, corresponding to approximately 0.27~s and 0.53~s at 30~Hz. The long and short branch architecture for the pressure history was inspired by~\cite{zeng2026revisiting}.

\paragraph{Temporal features.}
The long-context branch receives the pressure and its first-order temporal differences, $\Delta p_i=p_i-p_{i-1}$ for adjacent samples. The resulting four-channel sequence $[p,\Delta p]_{t-l+1:t-l_s}\in\mathbb{R}^{4\times l_l}$ is processed by two temporal convolutional layers with 16 and 32 output channels, kernel size 3, and SiLU activations. Let $h_1,\ldots,h_H\in\mathbb{R}^{32}$ denote the resulting temporal features. We concatenate the final feature and the temporal mean, followed by a linear projection:
\begin{equation}
  z = W_z\left[h_H;\,\frac{1}{H}\sum_{j=1}^{H}h_j\right]+b_z,
  \qquad z\in\mathbb{R}^{32}.
  \label{eq:temporal_features}
\end{equation}

\paragraph{Frequency-domain features.}
\label{sec:fft}
To capture fine pressure variations, we compute five
spectral statistics per channel over the long-context
window: log total power, spectral centroid, and power
in three frequency bands (0--5, 5--10, and 10--15~Hz).
The resulting spectral feature $q\in\mathbb{R}^{10}$
is concatenated with the temporal feature $z$ to form
the long-context representation
$u_l=[z;q]\in\mathbb{R}^{42}$.
The spectral formulations are provided in
Appendix~\ref{app:spectral}.

\paragraph{State-conditioned gating.}
The short-context branch retains the recent pressure samples as $z_s=\operatorname{vec}(p_s)$. To modulate the contribution of tactile information according to the robot state, we apply learned sigmoid gates to both branches:
\begin{equation}
  \begin{aligned}
  \tilde{z}_l &= \sigma_l(x_{t - l_s +1:t})\odot u_l,\\
  \tilde{z}_s &= \sigma_s(x_{t - l_s +1:t})\odot z_s,\\
  z_f &= [\tilde{z}_l;\tilde{z}_s],
  \end{aligned}
  \label{eq:pressure_gating}
\end{equation}
where $x_{t-l_s+1:t}$ is the recent robot state, $\sigma_l$ and $\sigma_s$ are learned sigmoid gating functions, and $\odot$ denotes element-wise multiplication. This allows the policy to independently modulate recent and historical pressure information.

\subsection{Training and Deployment}
\label{sec:training}
\paragraph{Diffusion objective and action inpainting.}
Let $\mathcal{A}_t^0=(x_i,g_i,p_i)_{i=t}^{t+15}$ denote a demonstrated action chunk. We adopt training-time action-prefix conditioning~\cite{black2025training} to improve continuity across consecutive chunks. Given a binary prefix mask $M$ (one for known actions and zero otherwise), diffusion step $k$, and Gaussian noise $\epsilon\sim\mathcal{N}(0,I)$, the partially noised action chunk is
\begin{equation}
  \begin{aligned}
  \mathcal{A}_t^k ={}& M\odot\mathcal{A}_t^0 \\
  &+(1-M)\odot\left(\sqrt{\bar{\alpha}_k}\mathcal{A}_t^0
                  +\sqrt{1-\bar{\alpha}_k}\epsilon\right),
  \end{aligned}
  \label{eq:inpainting}
\end{equation}
where $\bar{\alpha}_k$ is the cumulative noise-schedule coefficient. The U-Net $\epsilon_\theta$ is trained to predict the noise on the unmasked actions using
\begin{equation}
  \mathcal{L}_{\mathrm{diff}}(\theta)=
  \mathbb{E}\left[\left\|(1-M)\odot
  \big(\epsilon-\epsilon_\theta(\mathcal{A}_t^k,k,c_t)\big)
  \right\|_2^2\right].
  \label{eq:diff}
\end{equation}
We remove repeated end-effector poses from the demonstrations to reduce stalling during deployment.

At inference, the overlapping prefix from the preceding predicted action chunk is held fixed during denoising. The remaining actions are generated conditioned on this prefix and the latest observations. We compensate for action execution latency following UMI~\cite{chi2024umi}.

\subsection{Closed-Loop Pressure Control}
\label{sec:control}
The predicted end-effector references $x^{\mathrm{ref}}_{t:t+15}$ are tracked using operational space control through OpenSai~\cite{khatib2002robotics,opensai}. Following FARM~\cite{farm2025}, we use a PI controller to track the predicted pressure reference $p^{\mathrm{ref}}_t$ with the gripper. Let $p_t^c$ denote the measured pressure used by the controller, in the same units as the reference. With error $e_t=p^{\mathrm{ref}}_t-p_t^c$ and integral state $I_t$, the closing correction is
\begin{equation}
  \Delta g_t = \operatorname{clip}(K_p e_t+K_i I_t,-\delta,\delta).
  \label{eq:pi}
\end{equation}
Under the convention that $g=0$ is fully closed and $g=1$ is fully open, a positive closing correction reduces the commanded gripper position:
\begin{equation}
  g^{\mathrm{cmd}}_{t+1} =
  \operatorname{clip}(g^{\mathrm{cmd}}_t-\Delta g_t,0,1).
  \label{eq:gripper_update}
\end{equation}
The integral accumulates the pressure error over time, stops accumulating when the command saturates, and is halved whenever the pressure target changes by more than 4~mbar between consecutive steps. The pressure controller operates at 30~Hz with $K_p=K_i=0.02$ and $\delta=0.2$.

\subsection{Tasks and Evaluation}
\label{sec:eval}
We evaluate two tasks designed to isolate complementary capabilities of tactile feedback (Table~\ref{tab:tasks}).

\begin{table}[ht]
  \centering
  \small
  \caption{Evaluation tasks, targeted tactile capabilities, and metrics.}
  \label{tab:tasks}
  \setlength{\tabcolsep}{3.5pt}
  \begin{tabular}{@{}p{0.21\linewidth}p{0.20\linewidth}p{0.25\linewidth}p{0.24\linewidth}@{}}
    \toprule
    Task & Capability & Feature tested & Metrics \\
    \midrule
    Blackberry picking & Force regulation & Closed-loop pressure control & Success, picks, grasp pressure \\
    Sorting & Object-state memory & Long-context encoder & Classification accuracy \\
    \bottomrule
  \end{tabular}
\end{table}

\paragraph{Blackberry picking.}
The objective of this task is to pick and transfer two
blackberries without crushing them. The workspace consists
of two aluminum tiles, with two blackberries initially placed
on the left tile. Berry positions and orientations are
randomized during data collection, with one berry in each
vertical half of the left tile. Starting above the right
tile, the robot sequentially picks each berry from the
left tile and deposits it on the right tile.
We collect 100 demonstrations and consider a trial
successful if both berries are picked.
For evaluation, we define 20 configurations of two berries, generated randomly. The first berry is placed at either the top, middle, or bottom location on the left vertical half of the aluminum tile, and the second berry is placed in the top, middle, or bottom location on the right vertical half of the tile. The berries are oriented
such that the gripper closes across either its maximum or
minimum width. The policy is evaluated once on
every configuration, with pressure and no-pressure trials
interleaved to mitigate session-dependent bias.
The naive pressure concatenation policy is evaluated on
the same configurations as our pressure-conditioned policy.

\paragraph{Sorting.}
The objective of this task is to classify one of three
objects through tactile interaction alone: a wire plug,
a lattice block, and a bag of screws.
During data collection, the object is placed at a fixed
position relative to the robot base. The operator grasps
the object and transfers it to its corresponding region
on a labeled sheet: K for the bag of screws, W for the wire
plug, and B for the lattice block.
We collect 60 demonstrations, with 20 grasps per object.
Policies are evaluated by classification accuracy, determined
by the region to which the robot moves, irrespective of
whether the object is successfully transported.
Each policy is evaluated over 30 trials, conducted in
three consecutive blocks of 10 trials for the lattice
block, bag of screws, and wire plug, respectively.
For the naive pressure concatenation baseline, we use a
pressure history of three samples, as the policy trained
with a history of 16 samples exhibited excessive jitter
during deployment despite successful training.
We hypothesize that directly conditioning the policy on
a longer, unstructured pressure history increases its
sensitivity to variations in tactile observations between
training and deployment.

\section{Results}
\label{sec:results}

\begin{table}[ht]
  \centering
  \small
  \caption{Success rate for blackberry picking, and classification accuracy for sorting (\%), for each policy. Naive pressure concatenation used the full pressure history without the closed-loop gripper controller for blackberry picking, and the three most recent pressure samples with the controller for sorting.}
  \label{tab:main}
  \begin{tabular}{@{}lcc@{}}
    \toprule
    Policy & Blackberry & Sorting  \\
    \midrule
    Diffusion Policy without pressure & 30.0 & 36.7  \\
    Naive pressure concatenation & 70.0 & 63.3 \\
    Long-context encoder without FFT & n/a & 53.3 \\
    \method\ (ours) & \textbf{80.0} & \textbf{83.3} \\
    \bottomrule
  \end{tabular}
\end{table}

\subsection{Blackberry Picking: Value of Closed-Loop Pressure Control}
\label{sec:res_berry}

\begin{figure}[!b]
  \centering
  \IfFileExists{figures/Berry_Results_Combined.png}{\includegraphics[width=\linewidth]{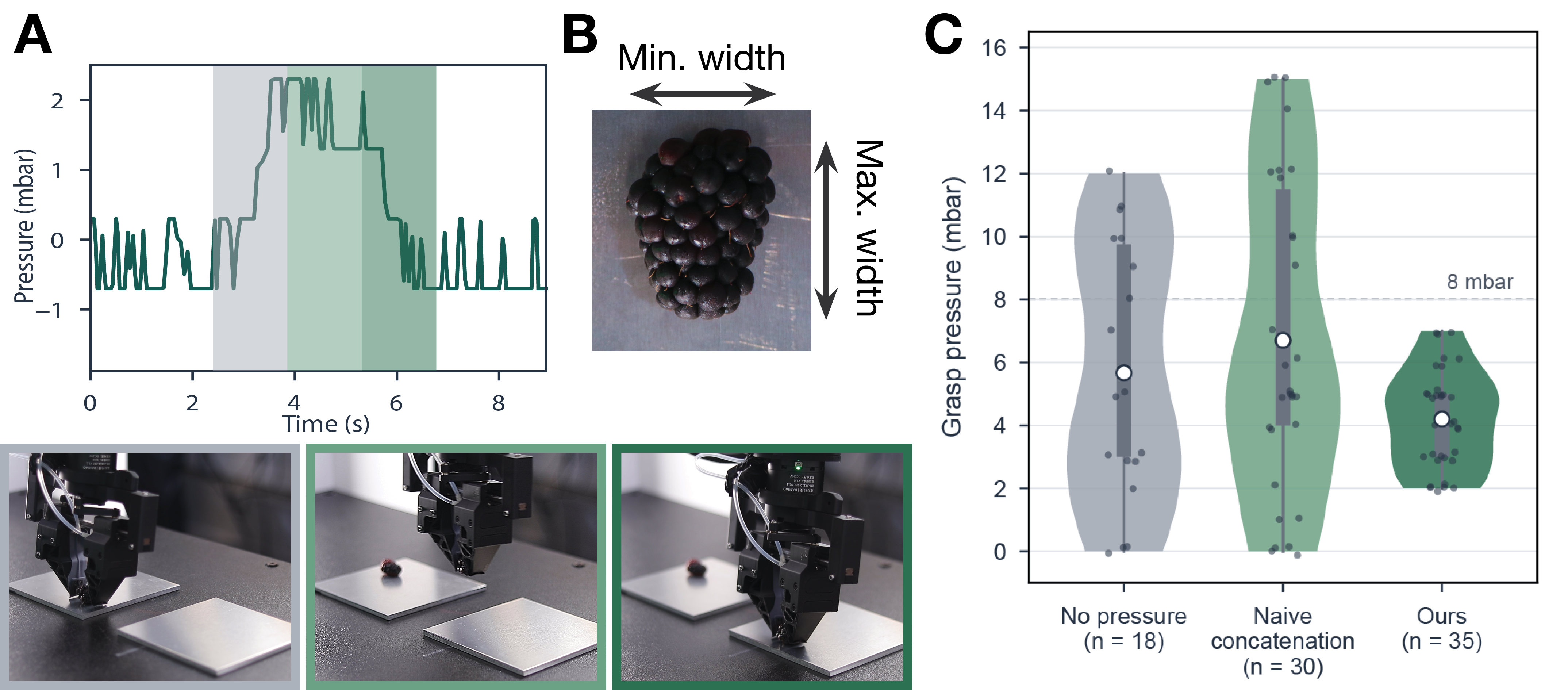}}{\figplaceholder{4cm}{FIGURE: upload the blackberry results figure}}
  \caption{\textbf{Blackberry picking.} \textbf{A} Pressure over a typical pick and place; the photographs show, from left to right, the pick, transport and place phases. \textbf{B} Max.~width and min.~width of a berry. \textbf{C} Violin plot of grasp pressure for each policy; white markers show the mean and the dashed line marks the 8~mbar threshold for high-pressure events. $n$ is the number of grasps with a pressure reading, out of 40 per policy.}
  \label{fig:berry}
\end{figure}

We first evaluated whether closed-loop pressure control improves picking of a fragile object. Each policy performed 20 trials, in each of which it picked two blackberries with randomized positions and orientations. With pressure observations, the success rate rose from 30\% to 80\% (Fisher's exact test, $p = 0.004$; Table~\ref{tab:berry}), and its individual picks succeeded far more often: on min.~width berries, where nearly all missed picks occurred, the share of grasp attempts that picked the berry rose from 8.5\% to 50.0\% ($p < 0.001$). A policy that received the same pressure history concatenated directly to its observations, without our closed-loop gripper controller, succeeded in 70\% of trials, not significantly fewer than ours ($p = 0.72$), but picked the berry in only 29.5\% of its grasp attempts on min.~width berries, compared with 50.0\% for ours ($p = 0.09$). Across valid grasps, our policy applied the lowest and most consistent pressure, with a mean of 4.20~mbar and a standard deviation of 1.55~mbar, compared with 5.67 and 4.14~mbar without pressure and 6.70 and 4.94~mbar with naive concatenation (Fig.~\ref{fig:berry}C). It never exceeded 8~mbar on a max.~width berry, whereas the policies without pressure and with naive concatenation did so on 15\% and 20\% of max.~width berries. These results indicate that tracking a predicted pressure target lets the policy grip firmly enough to pick the berry without crushing it, and that adding pressure as a raw observation is not enough to learn this behavior.

\begin{table}[ht]
  \centering
  \small
  \caption{Blackberry picking, 20 trials of two berries per policy.}
  \label{tab:berry}
  \begin{tabular}{@{}lccc@{}}
    \toprule
    & No pressure & Naive concatenation & Ours \\
    \midrule
    Success & 30.0\% & 70.0\% & \textbf{80.0\%} \\
    Successful picks, min.~width berries & 8.5\% & 29.5\% & \textbf{50.0\%} \\
    High-pressure events, max.~width berries & 15.0\% & 20.0\% & \textbf{0.0\%} \\
    Grasp pressure, mean (SD) & 5.67 (4.14) & 6.70 (4.94) & \textbf{4.20 (1.55)} \\
    Grasp pressure, maximum & 12 & 15 & \textbf{7} \\
    \bottomrule
  \end{tabular}
\end{table}

\subsection{Sorting: Value of Long Context}
\label{sec:res_class}

\begin{figure}[!b]
  \centering
  \includegraphics[width=\linewidth]{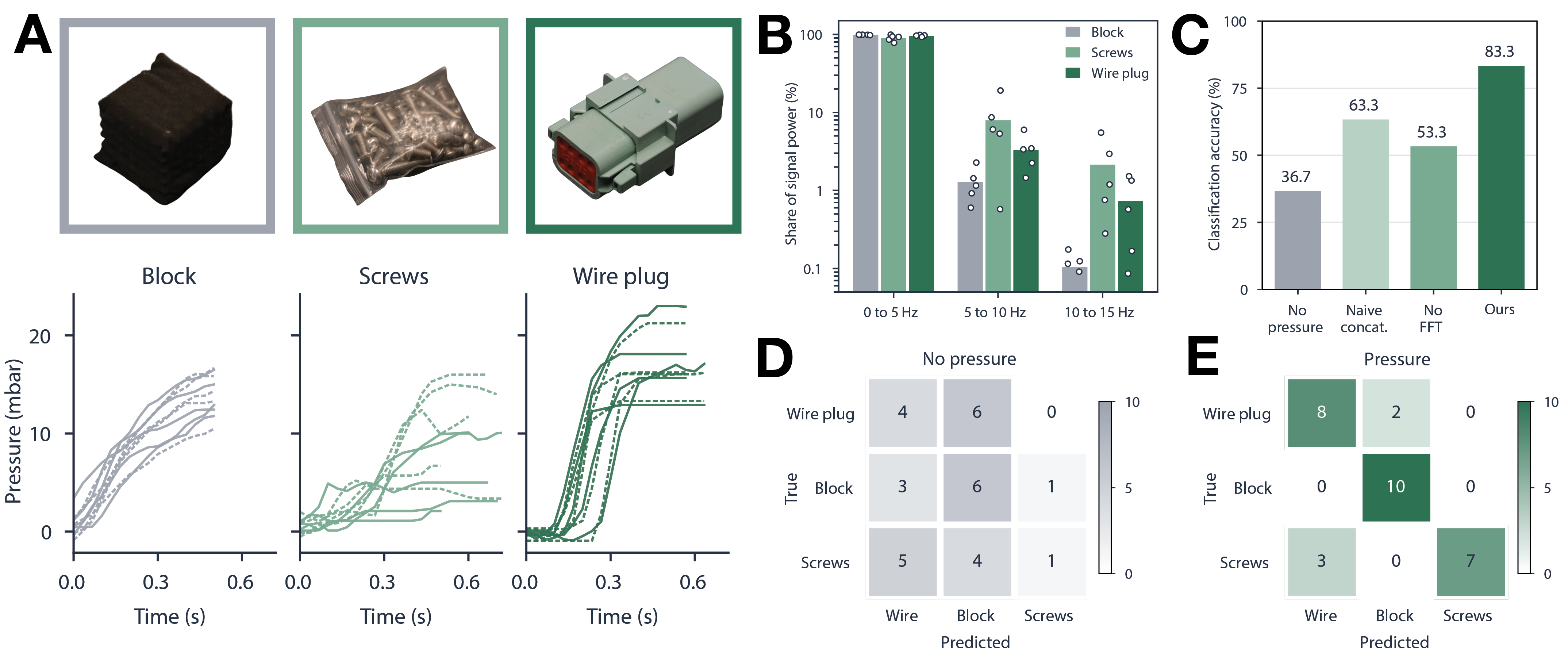}
  \caption{\textbf{Sorting by pressure signature.} \textbf{A}~Pressure during the grasp for each object, five demonstrations each; solid and dashed lines show the two sensors. \textbf{B}~Share of signal power in each frequency band; markers show individual demonstrations. \textbf{C}~Classification accuracy for each policy. Confusion matrices for the policy without pressure (\textbf{D}) and with the long-context pressure encoder (\textbf{E}), 30 trials each with 10 per object.}
  \label{fig:sorting}
\end{figure}

We next evaluated whether the long-context encoder lets the policy identify an object from the pattern of pressure it produces, without vision. Each policy sorted 30 objects, 10 each of a lattice block, a bag of screws and a wire plug (block, screws and wire plug below), the same objects as in the demonstrations. Our policy classified 83.3\% of objects correctly, compared with 36.7\% without pressure ($p < 0.001$; Fig.~\ref{fig:sorting}C--E and Table~\ref{tab:main}), and identified every block. Without pressure, the policy dropped the screws in 8 of 10 trials. We scored each trial by the zone the gripper moved to after the grasp, whether or not it still held the object, so the screws were counted as a wire plug in 5 trials, a block in 4 and screws in 1. Concatenating the three most recent pressure samples directly to the observations, with the closed-loop gripper controller, reached 63.3\% (a policy trained on the full history of 16 samples moved too erratically during deployment to be evaluated), and 60\% when the closed-loop gripper controller was also removed. Removing the frequency-domain features from our encoder reduced accuracy to 53.3\% ($p = 0.025$), mainly because the policy then classified the screws as a wire plug in 8 of 10 trials. These results indicate that the history of pressure during a grasp carries enough information to tell the objects apart, and that its frequency content is needed to separate the screws from the wire plug.





\FloatBarrier

\section{Discussion}
\label{sec:discussion}

The central contribution of this work is a framework in which pressure-based tactile signals enter standard diffusion policy one capability at a time: as a control target, as a history, and through its frequency content. Prior comparisons of tactile and vision-only policies established that tactile helps in general task success, but this work pinpoints the areas in which each mechanism of incorporating tactile provides an increase in policy success rate, through one existing and one novel task.
\paragraph{Closed-loop pressure control.}
The blackberry task isolates force regulation, since its window of 8 samples leaves little room for memory. Naive concatenation succeeded nearly as often as our policy (70\% against 80\%), yet it applied the highest and most variable grasp pressure of the three policies and exceeded 8~mbar on a fifth of the max.~width berries. Naive concatenation still improved grasping, raising successful picks on min.~width berries from 8.5\% to 29.5\%. One possible explanation is that pressure separates incomplete grasps, where the reading stays near zero, from complete ones, so the policy learns to close further when a grasp is incomplete. However, pressure regulation appeared only when pressure became a target that a low-level controller tracks, as the naive pressure model had very large variance on its exerted pressures. This supports the argument of FARM~\cite{farm2025} that touch is more effective as a control target than as a passive observation, and extends it to a pressure signal that is measured directly.

\paragraph{Long context.}
In the sorting task, two observations suggest that the performance gain is primarily attributable to the representation of pressure history rather than the closed-loop controller. First, naive concatenation achieved 63.3\% with the closed-loop controller and 60.0\% without it, indicating only a marginal improvement from closed-loop gripper control (Table~\ref{tab:main}). Second, extending the temporal context alone was insufficient: our encoder without frequency-domain features achieved only 53.3\% accuracy, with misclassifications occurring primarily between the wire plug and the screws. We hypothesize that the long-context encoder captures coarse temporal features, such as changes in pressure, but struggles to extract finer vibrational signatures, such as those generated by the movement of screws during grasping (Fig.~\ref{fig:sorting}A,B). Incorporating FFT features increased the accuracy of \method{} to 83.3\%. This suggests that explicit frequency-domain features facilitate the extraction of discriminative tactile signatures, consistent with previous findings in tactile material classification \cite{jamali2010material}.

\paragraph{Where pressure helps.}
Taken together, the two tasks separate three roles of pressure in an imitation learning policy: as a control target, it regulates grip force; as a history, it gives the policy a memory of contact; and in its frequency content, it exposes signatures such as crackle that no single reading contains. They also show that how the signal enters the policy matters as much as its presence, as comparisons of tactile and vision-only policies have found~\cite{luu2025manifeel,saka2026contact,xue2025reactive}: the same pressure signal helped, did little or could not be trained on, depending on its encoding. None of this required tactile images. Two pressure channels sampled at 30~Hz keep long histories cheap to process and leave the rest of Diffusion Policy~\cite{chi2023diffusion} unchanged.

\section{Conclusion}
\label{sec:conclusion}

We added pressure sensing to a standard diffusion policy one feature at a time and tested each feature on a task that depends on it. Closed-loop pressure control let the policy pick blackberries with lower and more consistent pressure, a long-context encoder let it sort objects without vision, and frequency-domain features of the pressure history improved its object detection accuracy. Our study has several limitations. Each condition was evaluated over 20 to 30 trials, the ablations of the encoder are partial, and all experiments used one parallel gripper with two pressure sensors and demonstrations collected by teleoperation. Diffusion Policy also executes its actions in open-loop chunks, which limits how quickly it can react to a change in contact. In future work, we will combine our encoder with a fast tactile loop beneath the policy~\cite{xue2025reactive}, and validate it on demonstrations collected without a robot, such as with UMI~\cite{chi2024umi}, and on multi-fingered hands.

\section*{Acknowledgments}
We thank Chuer Pan and Dr.~Ava Chen for their advice on technical matters, and Paola Peraza Calderon, Louis Domart and Brianna Liang for their support. This research was funded by Haptica,~Inc.

\bibliographystyle{unsrtnat}
{\raggedright
\bibliography{references}

@article{adeniji2025feel,
  title   = {Feel the Force: Contact-Driven Learning from Humans},
  author  = {Adeniji, Ademi and Chen, Zhuoran and Liu, Vincent and Pattabiraman, Venkatesh and Bhirangi, Raunaq and Haldar, Siddhant and Abbeel, Pieter and Pinto, Lerrel},
  journal = {arXiv preprint arXiv:2506.01944},
  year    = {2025}
}

@article{farm2025,
  title   = {Tactile-Conditioned Diffusion Policy for Force-Aware Robotic Manipulation},
  author  = {Helmut, Erik and Funk, Niklas and Schneider, Tim and de Farias, Cristiana and Peters, Jan},
  journal = {arXiv preprint arXiv:2510.13324},
  year    = {2025}
}

@inproceedings{torne2025ptp,
  title     = {Learning Long-Context Diffusion Policies via Past-Token Prediction},
  author    = {Torne Villasevil, Marcel and Tang, Andy and Liu, Yuejiang and Finn, Chelsea},
  booktitle = {Proceedings of The 9th Conference on Robot Learning (CoRL)},
  series    = {Proceedings of Machine Learning Research},
  volume    = {305},
  pages     = {1744--1755},
  year      = {2025}
}

@inproceedings{xue2025reactive,
  title     = {Reactive Diffusion Policy: Slow-Fast Visual-Tactile Policy Learning for Contact-Rich Manipulation},
  author    = {Xue, Han and Ren, Jieji and Chen, Wendi and Zhang, Gu and Fang, Yuan and Gu, Guoying and Xu, Huazhe and Lu, Cewu},
  booktitle = {Robotics: Science and Systems (RSS)},
  year      = {2025}
}

@article{bhirangi2024anyskin,
  title   = {AnySkin: Plug-and-play Skin Sensing for Robotic Touch},
  author  = {Bhirangi, Raunaq and Pattabiraman, Venkatesh and Erciyes, Enes and Cao, Yifeng and Hellebrekers, Tess and Pinto, Lerrel},
  journal = {arXiv preprint arXiv:2409.08276},
  year    = {2024}
}

@misc{brooks2025dexterity,
  title        = {Why Today's Humanoids Won't Learn Dexterity},
  author       = {Brooks, Rodney},
  year         = {2025},
  month        = sep,
  howpublished = {\url{https://rodneybrooks.com/why-todays-humanoids-wont-learn-dexterity/}},
  note         = {Blog post, 26 September 2025}
}

@article{luu2025manifeel,
  title   = {ManiFeel: Benchmarking and Understanding Visuotactile Manipulation Policy Learning},
  author  = {Luu, Quan Khanh and Zhou, Pokuang and Xu, Zhengtong and Zhang, Zhiyuan and Qiu, Qiang and She, Yu},
  journal = {arXiv preprint arXiv:2505.18472},
  year    = {2025}
}

@article{funk2025match,
  title   = {On the Importance of Tactile Sensing for Imitation Learning: A Case Study on Robotic Match Lighting},
  author  = {Funk, Niklas and Chen, Changqi and Schneider, Tim and Chalvatzaki, Georgia and Calandra, Roberto and Peters, Jan},
  journal = {arXiv preprint arXiv:2504.13618},
  year    = {2025}
}

@article{zorin2026taco,
  title   = {TacO: Benchmarking Tactile Sensors for Object Manipulation},
  author  = {Zorin, Anya and Si, Zilin and Park, Myungsun and Park, Junsung and Buynitsky, Alexiy and Bhadang, Sachin and Park, Taejun and Yoon, Sohee John and Park, Yong-Lae and Kroemer, Oliver and Temel, Zeynep and Tolley, Michael T. and Yi, Sha and Wang, Xiaolong},
  journal = {arXiv preprint arXiv:2605.21976},
  year    = {2026}
}

@article{saka2026contact,
  title   = {CONTACT: CONtact-aware TACTile Learning for Robotic Disassembly},
  author  = {Saka, Yosuke and Hu, Jyun-Chi and Desai, Adeesh and Zhang, Zhiyuan and Zhang, Bihao and Luu, Quan Khanh and Prince, Md Rakibul Islam and Zheng, Minghui and She, Yu},
  journal = {arXiv preprint arXiv:2603.08560},
  year    = {2026}
}

@article{wang2026tacmamba,
  title   = {TacMamba: A Tactile History Compression Adapter Bridging Fast Reflexes and Slow VLA Reasoning},
  author  = {Wang, Zhenan and Wang, Yanzhe and Ren, Meixuan and Li, Peng and Liu, Yang and Nie, Yifei and Long, Limin and Ye, Yun and Wang, Xiaofeng and Zhu, Zhen and Dong, Huixu},
  journal = {arXiv preprint arXiv:2603.01700},
  year    = {2026}
}

@article{swann2025dexfruit,
  title   = {DexFruit: Dexterous Manipulation and Gaussian Splatting Inspection of Fruit},
  author  = {Swann, Aiden and Qiu, Alex and Strong, Matthew and Zhang, Angelina and Morstein, Samuel and Rayle, Kai and Kennedy III, Monroe},
  journal = {arXiv preprint arXiv:2508.07118},
  year    = {2025}
}

@article{shang2025forte,
  title   = {FORTE: Tactile Force and Slip Sensing on Compliant Fingers for Delicate Manipulation},
  author  = {Shang, Siqi and Seo, Mingyo and Zhu, Yuke and Chin, Lillian},
  journal = {arXiv preprint arXiv:2506.18960},
  year    = {2025}
}

@article{xie2024force,
  title   = {Just Add Force for Contact-Rich Robot Policies},
  author  = {Xie, William and Caldararu, Stefan and Correll, Nikolaus},
  journal = {arXiv preprint arXiv:2410.13124},
  year    = {2024}
}

@article{vanwyk2018slip,
  title   = {Slip Detection: Analysis and Calibration of Univariate Tactile Signals},
  author  = {Van Wyk, Karl and Falco, Joe},
  journal = {arXiv preprint arXiv:1806.10451},
  year    = {2018}
}

@article{fernandez2014slip,
  title   = {Micro-Vibration-Based Slip Detection in Tactile Force Sensors},
  author  = {Fernandez, Raul and Payo, Ismael and Vazquez, Andres S. and Becedas, Jonathan},
  journal = {Sensors},
  volume  = {14},
  number  = {1},
  pages   = {709--730},
  year    = {2014}
}

@inproceedings{chi2023diffusion,
  title     = {Diffusion Policy: Visuomotor Policy Learning via Action Diffusion},
  author    = {Chi, Cheng and Xu, Zhenjia and Feng, Siyuan and Cousineau, Eric and Du, Yilun and Burchfiel, Benjamin and Tedrake, Russ and Song, Shuran},
  booktitle = {Robotics: Science and Systems (RSS)},
  year      = {2023}
}

@inproceedings{chi2024umi,
  title     = {Universal Manipulation Interface: In-The-Wild Robot Teaching Without In-The-Wild Robots},
  author    = {Chi, Cheng and Xu, Zhenjia and Pan, Chuer and Cousineau, Eric and Burchfiel, Benjamin and Feng, Siyuan and Tedrake, Russ and Song, Shuran},
  booktitle = {Robotics: Science and Systems (RSS)},
  year      = {2024}
}

@article{agarwal2026long,
  title   = {Training and Evaluating Diffusion Policies with Long Context Lengths},
  author  = {Agarwal, Abhinav and Wei, Adam and Kargin, Taylan and Zeng, Michael and Becker, Cole and Day{\i}, Arif Kerem and Parrilo, Pablo and Ozdaglar, Asuman and Tedrake, Russ},
  journal = {arXiv preprint arXiv:2606.16447},
  year    = {2026}
}

@article{guan2026dssp,
  title   = {DSSP: Diffusion State Space Policy with Full-History Encoding},
  author  = {Guan, Zhiyuan and Hu, Jianshu and Fang, Han and Jiang, Yunpeng and Huang, Yize and Li, Shujia and Li, Xiao and Ban, Yutong},
  journal = {arXiv preprint arXiv:2605.14598},
  year    = {2026}
}

@article{jin2026tacwam,
  title   = {TacWAM: Anchor-Guided World Action Model with Mechanics-Aware Tactile Prediction},
  author  = {Jin, Lei and Ma, Yiding and Zhang, Xin and Gao, Chen and Wu, Wei and Li, Yong},
  journal = {arXiv preprint arXiv:2607.28391},
  year    = {2026}
}

@article{zhang2026ttp,
  title   = {Human-Centric Transferable Tactile Pre-Training for Dexterous Robotic Manipulation},
  author  = {Zhang, Chi and Cai, Penglin and Xi, Ziheng and Yuan, Haoqi and Luo, Hao and Zhang, Wanpeng and Zheng, Sipeng and Xu, Chaoyi and Lu, Zongqing},
  journal = {arXiv preprint arXiv:2607.01067},
  year    = {2026}
}

@article{deshmukh2026baoding,
  title   = {No Eyes, No Problem: What Does Touch Contribute to Blind Baoding Ball Manipulation?},
  author  = {Deshmukh, Ayush and Agarwal, Nalin and Miller, Elle and Vijayakumar, Sethu},
  journal = {arXiv preprint arXiv:2610.23438},
  year    = {2026}
}

@inproceedings{abubucker2024tactilememory,
  title     = {TactileMemory: Multi-Fingered Simultaneous Shape and Pose Identification Using Contact Traces},
  author    = {Abubucker, Mohammed Shameer and Meier, Martin and Haschke, Robert and Ritter, Helge},
  booktitle = {IEEE-RAS International Conference on Humanoid Robots (Humanoids)},
  pages     = {819--826},
  year      = {2024},
  doi       = {10.1109/Humanoids58906.2024.10769965}
}

@article{lee2026beacon,
  title   = {BEACON: Belief-Enabled Adaptive CONtrol for Imitation Learning under Uncertainty},
  author  = {Lee, Moonyoung and Bhattacharya, Soumojit and Kantor, George and Kroemer, Oliver},
  journal = {arXiv preprint arXiv:2609.22730},
  year    = {2026}
}

@article{jian2026slipsense,
  title   = {SlipSense: Multimodal Tactile Learning for Low-Latency and Generalized Slip Detection},
  author  = {Jian, Tong and Thurvas Senthil Kumar, Aditya and Li, Xinyi and Chen, Ziling and Dai, Tianyu and Sengul, Ali and Grimaldi, Matteo and Lu, Wenjie and Nabi, Saleh and Yu, Tao},
  journal = {arXiv preprint arXiv:2609.15910},
  year    = {2026}
}

@inproceedings{higuera2024sparsh,
  title     = {Sparsh: Self-supervised touch representations for vision-based tactile sensing},
  author    = {Higuera, Carolina and Sharma, Akash and Bodduluri, Chaithanya Krishna and Fan, Taosha and Lancaster, Patrick and Kalakrishnan, Mrinal and Kaess, Michael and Boots, Byron and Lambeta, Mike and Wu, Tingfan and Mukadam, Mustafa},
  booktitle = {Proceedings of The 8th Conference on Robot Learning (CoRL)},
  series    = {Proceedings of Machine Learning Research},
  volume    = {270},
  pages     = {885--915},
  year      = {2025}
}

@inproceedings{yuan2015shear,
  title     = {Measurement of Shear and Slip with a GelSight Tactile Sensor},
  author    = {Yuan, Wenzhen and Li, Rui and Srinivasan, Mandayam A. and Adelson, Edward H.},
  booktitle = {IEEE International Conference on Robotics and Automation (ICRA)},
  pages     = {304--311},
  year      = {2015},
  doi       = {10.1109/ICRA.2015.7139016}
}

@article{torne2026mem,
  title   = {MEM: Multi-Scale Embodied Memory for Vision Language Action Models},
  author  = {Torne, Marcel and Pertsch, Karl and Walke, Homer and Vedder, Kyle and Nair, Suraj and Ichter, Brian and Ren, Allen Z. and Wang, Haohuan and Tang, Jiaming and Stachowicz, Kyle and Dhabalia, Karan and Equi, Michael and Vuong, Quan and Springenberg, Jost Tobias and Levine, Sergey and Finn, Chelsea and Driess, Danny},
  journal = {arXiv preprint arXiv:2603.03596},
  year    = {2026}
}

@inproceedings{sobolmark2026bpp,
  title     = {Long-Context Robot Imitation Learning by Focusing on Key History Frames},
  author    = {Sobol Mark, Max and Liang, Jacky and Attarian, Maria and Fu, Chuyuan and Dwibedi, Debidatta and Kumar, Aviral and Shah, Dhruv},
  booktitle = {Robotics: Science and Systems (RSS)},
  year      = {2026}
}

@inproceedings{shah2026halo,
  title     = {Memory Retrieval in Visuomotor Policies for Long-Horizon Robot Control},
  author    = {Shah, Rutav and Li, Yisu and Bello, Femi and Zhu, Yuke and Mart{\'i}n-Mart{\'i}n, Roberto},
  booktitle = {Robotics: Science and Systems (RSS)},
  year      = {2026}
}

@article{khatib2002robotics,
  title   = {Robotics and Interactive Simulation},
  author  = {Khatib, Oussama and Brock, Oliver and Chang, Kyong-Sok and Conti, Fran{\c{c}}ois and Ruspini, Diego and Sentis, Luis},
  journal = {Communications of the ACM},
  volume  = {45},
  number  = {3},
  pages   = {46--51},
  year    = {2002}
}

@misc{opensai,
  title        = {{OpenSai}: Open-Source Simulation and Active Interfaces Framework},
  author       = {Jorda, M. and Chong, W. and VanCleave, M. and Khatib, O.},
  organization = {Stanford Robotics Center},
  howpublished = {\url{https://github.com/manips-sai-org/OpenSai}},
  note         = {Accessed November 2026},
  year         = {2026}
}

@article{dupasquier2026wearable,
  title   = {A Wearable Pneumatic Device for Continuous, Closed-Loop, Bidirectional Tactile Interaction},
  author  = {{du Pasquier}, Cosima and Smith, Aliyah and Huber, Serin and Phelps, Joshua and Cohen, Ilana A. and Chen, Ava and Kennedy, III, Monroe and Okamura, Allison M.},
  journal = {arXiv preprint arXiv:2609.00612},
  year    = {2026},
  url     = {https://arxiv.org/abs/2609.00612}
}

@inproceedings{jamali2010material,
  title={Material classification by tactile sensing
         using surface textures},
  author={Jamali, Nawid and Sammut, Claude},
  booktitle={2010 IEEE International Conference on
             Robotics and Automation},
  year={2010},
  organization={IEEE}
}

@article{johansson2009coding,
  title   = {Coding and use of tactile signals from the fingertips in object manipulation tasks},
  author  = {Johansson, Roland S. and Flanagan, J. Randall},
  journal = {Nature Reviews Neuroscience},
  volume  = {10},
  number  = {5},
  pages   = {345--359},
  year    = {2009},
  doi     = {10.1038/nrn2621}
}

@article{lederman1987hand,
  title   = {Hand Movements: A Window into Haptic Object Recognition},
  author  = {Lederman, Susan J. and Klatzky, Roberta L.},
  journal = {Cognitive Psychology},
  volume  = {19},
  number  = {3},
  pages   = {342--368},
  year    = {1987},
  doi     = {10.1016/0010-0285(87)90008-9}
}

@article{black2025training,
  title={Training-Time Action Conditioning for Efficient 
         Real-Time Chunking},
  author={Black, Kevin and Ren, Allen Z. and Equi, Michael 
          and Levine, Sergey},
  journal={arXiv preprint arXiv:2512.05964},
  year={2025}
}

@article{zeng2026revisiting,
  title={Revisiting Open-Loop Execution in Robotics:
         Toward Reactive, Higher-Performing Policies},
  author={Zeng, Michael and Agarwal, Abhinav and
          Bati, Ajay and Lee, Brian and
          Ancha, Siddharth and Tedrake, Russ},
  journal={arXiv preprint arXiv:2608.15938},
  year={2026}
}
}

\clearpage
\appendix
\label{sec:appendix}

\outline{Parking lot for anything that is too detailed for the main text: hyperparameter tables, extra plots, full confusion matrices, controller gains, data collection details. Write too much rather than too little; we move overflow here.}

\section{Teleoperation Mapping}
\label{sec:teleop}
The position and orientation of the Vive tracker, $\mathbf{p}_V(t)$ and $R_V(t)$, are expressed relative to their values at the start of teleoperation, $\mathbf{p}_{V,0}$ and $R_{V,0}$, and mapped into the robot frame with the fixed matrices
\begin{equation}
  A = \begin{bmatrix} -1 & 0 & 0 \\ 0 & 0 & 1 \\ 0 & 1 & 0 \end{bmatrix}, \qquad
  B = \begin{bmatrix} 1 & 0 & 0 \\ 0 & -1 & 0 \\ 0 & 0 & -1 \end{bmatrix}, \qquad
  C = R_z(-90^\circ) = \begin{bmatrix} 0 & 1 & 0 \\ -1 & 0 & 0 \\ 0 & 0 & 1 \end{bmatrix}.
\end{equation}
The relative motion of the tracker is
\begin{equation}
  \mathbf{p}_\Delta(t) = \big(R_x(90^\circ) R_{V,0}\big)^\top A \big(\mathbf{p}_V(t) - \mathbf{p}_{V,0}\big), \qquad
  R_\Delta(t) = B \big(R_{V,0}^\top R_V(t)\big) B^\top,
\end{equation}
and the commanded end-effector pose follows as
\begin{equation}
  \mathbf{p}_{R,\text{cmd}}(t) = \mathbf{p}_{R,0} + s\,C \big(\mathbf{p}_\Delta(t) - \mathbf{p}_{\Delta,0}\big) , \qquad
  R_{R,\text{cmd}}(t) = \tilde{R}_\Delta(t) \tilde{R}_{\Delta,0}^\top R_{R,0},
\end{equation}
where $\tilde{R}_\Delta(t) = C R_\Delta(t) C^\top$ and $s$ is a scaling factor. The value of \(s\) used was \(0.5\).

\section{Spectral Feature Computation}
\label{app:spectral}

For each pressure channel $c\in\{1,2\}$, we compute
the discrete Fourier transform over the long-context
window of length $l_l$:

\begin{equation}
    F_{c,m} =
    \sum_{n=0}^{l_l-1}
    (p_{t-l+1+n})_c
    e^{-2\pi\mathrm{i}mn/l_l}.
    \label{eq:pressure_fft}
\end{equation}

The corresponding one-sided power spectrum and
frequency bins are given by

\begin{equation}
    S_{c,m}=|F_{c,m}|^2, \qquad
    f_m=\frac{f_s m}{l_l},
\end{equation}

where $f_s=30$~Hz and
$m=0,\ldots,\lfloor l_l/2\rfloor$.

\paragraph{Log total power.}
\begin{equation}
    L_c = \log\left(
    \varepsilon+\sum_m S_{c,m}
    \right).
\end{equation}

\paragraph{Spectral centroid.}
\begin{equation}
    C_c =
    \frac{\sum_m f_m S_{c,m}}
    {\varepsilon+\sum_m S_{c,m}}.
\end{equation}

\paragraph{Band power.}
\begin{equation}
    B_{c,j} =
    \sum_{m:\,f_m\in\mathcal{B}_j} S_{c,m},
    \qquad j\in\{1,2,3\}.
\end{equation}

The frequency bands are defined as
\begin{equation}
    \mathcal{B}_1=[0,5), \quad
    \mathcal{B}_2=[5,10), \quad
    \mathcal{B}_3=[10,15]\ \mathrm{Hz},
\end{equation}

where $\varepsilon>0$ is a small constant used for
numerical stability. The spectral features are
concatenated across both pressure channels:

\begin{equation}
    q_c=[L_c,C_c,B_{c,1},B_{c,2},B_{c,3}],
\end{equation}

\begin{equation}
    q=[q_1;q_2]\in\mathbb{R}^{10}.
    \label{eq:spectral_feature}
\end{equation}

\section{Training Details}
\label{app:training_details}

\begin{table}[H]
\centering
\small
\caption{Training configurations for the blackberry and
sorting tasks.}
\label{tab:training_config}
\begin{tabular}{lll}

\hline
\textbf{Feature} & \textbf{Blackberry} & \textbf{Sorting} \\
\hline
Demonstrations & 100 & 60 \\
Pressure channels & 2 & 2 \\
Pressure history & 8 samples & 16 samples \\
Pressure rate & 30 Hz & 30 Hz \\
Pose and gripper history & 2 samples, stride 3 & 2 samples, stride 3 \\
Point-cloud encoder & R3D & Not used \\
Point-cloud observations & 2, stride 3 & --- \\
Predicted actions & Pose, gripper, pressure target & Pose, gripper, pressure target \\
Action horizon & 16, stride 3 & 16, stride 3 \\
Action-prefix steps & 3 & 1 \\
Normalization & Linear & Linear \\
\hline
Policy & Diffusion U-Net & Diffusion U-Net \\
Diffusion scheduler & DDIM & DDIM \\
Training diffusion steps & 50 & 50 \\
Inference diffusion steps & 16 & 16 \\
U-Net dimensions & $[256,512,1024]$ & $[256,512,1024]$ \\
Optimizer & AdamW & AdamW \\
Learning rate & $3\times10^{-4}$ & $3\times10^{-4}$ \\
Backbone learning rate & $3\times10^{-5}$ & $3\times10^{-5}$ \\
Learning-rate schedule & Cosine & Cosine \\
Warmup & 50 steps & 50 steps \\
Batch size & 64 & 64 \\
Configured epochs & 200 & 200 \\
Precision & BF16 & BF16 \\
Exponential moving average & Yes & Yes \\
Train/validation split & 80/20 & 80/20 \\
\hline
Pose modality dropout & 0.20 & 0.20 \\
Gripper modality dropout & 0.05 & 0.05 \\
Long-range pressure noise std. & 0.02 & 0.02 \\
Point-cloud dropout & 0.10 & --- \\
Point-cloud samples & 1,024 & --- \\
\hline \\
Last logged epoch & 199 & 199 \\
\hline
\end{tabular}
\end{table}

\end{document}